\documentclass[11pt]{article}

\usepackage[final]{acl}

\usepackage{times}
\usepackage{latexsym}

\usepackage[T1]{fontenc}

\usepackage[utf8]{inputenc}

\usepackage{microtype}

\usepackage{inconsolata}

\usepackage{graphicx}
\usepackage{tikz}
\usepackage{tabularx}
\usepackage{amsmath}
\usepackage{multirow}

\graphicspath{{figures/}}
\title{Characterizing Native-Language Variation in Learner English Representations}

\author{Haein Jeon \\
  Ewha Womans University \\ Republic of Korea \\
  \texttt{hijeon@ewha.ac.kr} \\}

\begin{document}
\maketitle
\begin{abstract}
Learner English varies systematically with the writer's first language (L1). Native Language Identification has shown that this variation supports accurate L1 prediction, but classification accuracy alone does not tell us how the variation appears inside a model's representations, or how much of it reduces to surface lexical cues. We ask a representation-level question instead: is L1-associated variation linearly recoverable from frozen pretrained encoders, and how much of it survives controls on corpus, topic, and surface form? We probe five encoders on essays from Write \& Improve 2024 and EFCAMDAT, two learner corpora with different corpus designs. Across both corpora, all five encoders recover L1-associated information above control baselines and show consistent positive margins over a word unigram--bigram TF--IDF baseline. Monolingual and multilingual encoders perform comparably, with no consistent advantage for multilingual pretraining. Holding out writing prompts and using grammatically corrected essays each lower performance without removing the signal. In Write \& Improve, stronger L1 separability is associated with specific error categories in specific L1 groups, in ways consistent with known English--L1 structural contrasts, linking representation-level separability to interpretable patterns in learner production.

\end{abstract}

\section{Introduction}
\label{s:intro}

Learner English often contains L1-associated variation in lexical, grammatical, and discourse patterns. Native Language Identification (NLI) research has established that learner English contains recoverable signals of a writer's first language \cite{tetreault2013report,malmasi2015large}. What remains unclear is what kind of information makes L1 prediction possible. The signal may reflect linguistic transfer, corpus-specific cues, or some combination of the two \cite{uluslu2025robust}.

The difficulty is that NLI accuracy is not self-explanatory. 
High performance may reflect transfer-related patterns in learner production, but it may also reflect topic vocabulary, prompt-specific writing patterns, cultural references, or other corpus-specific cues. 
A signal tied only to prompt vocabulary or surface grammatical errors would say little about variation beyond such surface cues.
Less attention has been paid to whether this variation remains recoverable from frozen encoder representations across corpora, and whether the recoverable signal connects to interpretable patterns in learner production.

We focus on the representational status of this signal: where it appears in pretrained encoders and whether it remains recoverable across changes in corpus, topic, and surface form. Probing studies have shown that grammatical and semantic properties are accessible across layers of pretrained encoders \cite{tenney2019bert,belinkov2022probing}. We use this framework to ask whether L1-associated variation is also accessible in frozen representations of learner English.

\begin{figure}[t]
  \centering
  \includegraphics[width=\columnwidth]{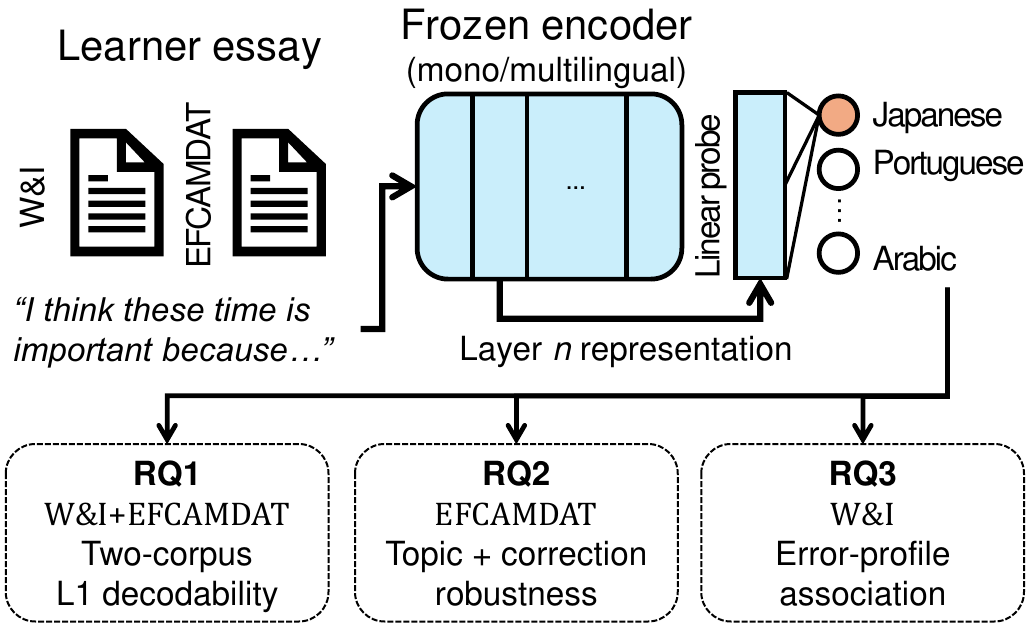}
  \caption{Experimental pipeline. Essays from two learner corpora are encoded by five frozen encoders; layer-wise mean-pooled representations are probed with a linear probe across three research questions.}
  \label{fig:pipeline}
\end{figure}

We probe five pretrained encoders on essays from two learner corpora: Write \& Improve 2024 \cite{nicholls2024writeimprove}, which includes self-reported L1 labels, and EFCAMDAT \cite{geertzen2013automatic}, where the L1 labels are corpus-defined proxies based on recorded nationality. The two corpora provide parallel within-corpus tests of L1 decodability; we also evaluate cross-corpus transfer between them. We then evaluate two control conditions, topic-heldout evaluation and grammatical correction, and examine whether stronger L1 separability is associated with grammatical error profiles. Figure~\ref{fig:pipeline} summarizes the two-corpus probing pipeline and its three analysis components.

Across both corpora, all five encoders show consistent L1 decodability. Monolingual and multilingual encoders perform comparably, with no consistent advantage for multilingual pretraining. Holding out prompts and using corrected essays each lower performance, but neither removes the signal. In Write \& Improve, stronger L1 separability also aligns with error patterns that are consistent with known English--L1 structural contrasts.

This paper makes three contributions. First, we characterize the representational status of L1-associated variation in learner English across two learner corpora and evaluate cross-corpus transfer. Second, we show that this recoverability persists under held-out-prompt evaluation and grammatical correction. Third, in W\&I, stronger L1 separability is associated with specific grammatical error profiles that are consistent with known English--L1 structural contrasts, and we test the four focal associations with targeted category-specific corrections.

\section{Related Work}
\label{s:related_work}
\subsection{Native Language Identification and Cross-Corpus Generalization}
\label{ss:NLI}

NLI classifies a writer's first language from their second-language production. Since the introduction of TOEFL11 \citep{blanchard2013toefl11, tetreault2013report}, the task has been studied with feature-engineered classifiers \citep{malmasi2015large, malmasi2017report} and more recently zero-shot approaches using large language models \citep{zhang2023native}. Recent work has also examined NLI across contemporary and multilingual settings \citep{goswami-etal-2024-native,goswami-etal-2025-multilingual}. Strong performance on standard benchmarks shows that learner writing contains recoverable L1-associated signals. However, high within-corpus accuracy does not guarantee that these signals reflect generalizable learner-language patterns: NLI systems can exploit topic-correlated cues, including cultural references, proper nouns, and prompt-specific vocabulary that happen to align with L1 labels \citep{uluslu2025robust}.

Manual feature-based work provides complementary evidence about the cues themselves; for example, \citet{rabinovich-etal-2018-native} show L1-related effects in second-language lexical choice. Cross-corpus evaluation is therefore an important test case. \citet{malmasi2015large} showed that cross-corpus performance is substantially lower than within-corpus accuracy, suggesting that some learned features are corpus-specific rather than reflecting generalizable L1-associated patterns. This motivates a representation-level question: whether L1-associated signals are recoverable in independently collected learner corpora with different corpus designs.

\subsection{Probing Encoder Representations}
Probing classifiers test what linguistic information is linearly recoverable from pretrained encoder representations. Prior work has identified layer-wise patterns for syntactic and semantic properties in BERT-family models \citep{tenney2019bert,hewitt2019structural, rogers2020primer}, and probe accuracy is interpreted as evidence that a property is accessible in the representation under the chosen classifier family \citep{belinkov2022probing, agarwal-etal-2025-mechanisms}.

Prior work has shown that multilingual encoders such as mBERT 
and XLM-R retain language identity and typological information 
across layers \citep{libovicky2020language,zheng2022probing}, 
but whether this carries over to learner-produced English, where 
all inputs share the same surface language, is less clear.

\subsection{L1 Transfer and Learner Error Profiles}
L1 transfer refers to systematic influence from a learner's first language on second-language production, appearing in morphosyntactic patterns, lexical choice, and discourse organization \citep{odlin1989language,jarvis2008crosslinguistic,murakami2016l1}. Large learner corpora such as EFCAMDAT \citep{geertzen2013automatic} and more recently LENS \citep{acharya2025tracing} have made it possible to study learner production across L1 backgrounds, proficiency levels, and populations. Recent work has shown that LLMs can reproduce such patterns in generated text \citep{gao2025can}, though it is less clear whether comparable patterns are recoverable from the representations of actual learner writing.

Grammatical error profiles help make the probing result more interpretable. Error categories such as article use, verbal morphology, and prepositions can vary systematically with learners' L1 backgrounds \citep{oksuz2025influence,btoosh2019tense,altakhaineh2019prepositions}. Large-scale corpus work has also shown that L1 background affects English article use across proficiency levels \citep{oksuz2025influence}. These findings suggest that L1-associated decodability may be linked to systematic error patterns, not only to topic or learner identity.

We therefore ask two questions: whether the signal remains recoverable after grammatical correction, and whether stronger L1 separability is associated with error profiles consistent with English--L1 structural contrasts.

\section{Methods}
\label{s:methods}

\subsection{Learner Corpora and Label Sources}
\label{ss:data}

We use two learner English corpora that differ in how L1 labels are assigned. The two-corpus design tests whether L1-associated signals in encoder representations remain recoverable across different label sources and corpus settings.

\textbf{Write \& Improve 2024.} Write \& Improve 2024 \citep{nicholls2024writeimprove} is a collection of English essays submitted to an online writing feedback platform. Each essay includes a self-reported L1 label and a CEFR proficiency rating. We use first-version essays, learners' initial unrevised submissions, because they reflect unedited production prior to any platform feedback or revision.
Restricting to the nine labels in the shared inventory yields 3,077 essays from 410 learners. Because many learners contribute multiple essays, all probing experiments use learner-level group splits to prevent essays from the same learner appearing in both training and test folds.

\textbf{EFCAMDAT.} EFCAMDAT \citep{geertzen2013automatic} is a large-scale learner corpus from an online English learning platform. EFCAMDAT does not provide self-reported individual L1 labels. Instead, it provides a corpus-defined L1 variable that groups learners by the dominant language associated with their recorded nationality: Brazilian learners are grouped as Portuguese, Saudi Arabian learners as Arabic, and so on. This is a population-level grouping variable, not a claim about any individual learner's native language. EFCAMDAT uses 15 internal proficiency levels that map onto CEFR bands: levels 1--3 correspond to A1, 4--6 to A2, 7--9 to B1, 10--12 to B2, and 13--15 to C1. For sampling, we combine the B2 and C1 ranges into a single upper-proficiency band because the highest levels contain fewer essays. We then sample 600 essays for each label in each of four proficiency bands, yielding 21,600 essays in total.

\textbf{Aligned-9 L1 label inventory.} We retain the nine L1 labels present in both corpora with sufficient essays to support learner-level cross-validation: Portuguese, Chinese, Spanish, Arabic, German, Italian, French, Japanese, and Turkish. Table~\ref{tab:data} summarizes the two corpus configurations.

\begin{table}
  \centering
  \small
  \begin{tabularx}{\columnwidth}{p{0.28\columnwidth}XX}
    \hline
    & \textbf{W\&I} & \textbf{EFCAMDAT} \\
    \hline
    Label source & self-reported & nationality-based proxy \\
    Labels       & 9             & 9 \\
    Essays       & 3,077         & 21,600 \\
    Sampling     & N/A          & stratified by label and proficiency \\
    \hline
  \end{tabularx}
  \caption{Dataset statistics for the two learner corpora.}
  \label{tab:data}
\end{table}

\textbf{Error annotation.} For the error-profile analysis in Section~\ref{ss:rq3}, we use W\&I M2 annotations produced with the ERRANT framework \citep{bryant2017automatic}. EFCAMDAT error annotations are available only for a subset of essays and use a different annotation scheme; we therefore restrict the error-profile analysis to W\&I. We aggregate ERRANT error types into four grammatically interpretable categories: verb morphology (VERB:TENSE, VERB:FORM, VERB:SVA), article and determiner use (DET), prepositions (PREP), and word order (WO). ERRANT assigns each edit a category describing the type of correction required, so these labels characterize edits rather than individual tokens. These categories correspond to grammatical dimensions extensively linked to L1 structural influence in SLA research \citep{jarvis2008crosslinguistic, oksuz2025influence, btoosh2019tense, altakhaineh2019prepositions}. Spelling, punctuation, and other surface-level categories are excluded. Error rates are normalized as counts per 100 words.

\subsection{Encoder Representations and Probing}
\label{ss:probing}

We probe five pretrained transformer encoders that span monolingual and multilingual pretraining: English BERT \citep{devlin2019bert}, 
RoBERTa \citep{liu2019roberta}, multilingual BERT \citep{devlin2019bert}, XLM-R \citep{conneau2020unsupervised}, and mDeBERTa-v3 \citep{he2023debertav3improvingdebertausing}. This comparison tests whether L1-associated signals in learner English are more recoverable in multilingual encoders, or are also accessible in English-only encoders.

For each essay, we extract hidden states from every transformer layer and compute a single essay representation by mean-pooling token-level hidden states, truncating input sequences to 256 tokens. Depending on the tokenizer, 16.2--26.5\% of W\&I essays and 1.3--4.8\% of EFCAMDAT essays exceed this limit; a 512-token sensitivity analysis is reported in Appendix~\ref{app:truncation}.
Mean pooling provides an architecture-agnostic summary of the full input without relying on a dedicated classification token, making it well-suited to comparing encoders with different pretraining objectives \citep{reimers2019}. CLS-pooling results are reported in 
Appendix~\ref{app:cls}.

At each layer, we train a multinomial logistic regression probe to predict the L1 label from the pooled representation. We use a linear probe to keep the classifier capacity limited and focus the analysis on information recoverable from the frozen representation \citep{belinkov2022probing}. Here, \emph{L1 information} refers to information predictive of the L1 label, and \emph{decodability} to its linear recoverability by the probe. In RQ3, \emph{separability} is measured by the true-L1 probe margin.

Evaluation uses stratified 5-fold cross-validation with folds defined by learner ID, so no learner contributes essays to both train and test. W\&I labels are unevenly distributed across L1 groups, ranging from 152 essays (German) to 834 (Spanish); class weights are set inversely proportional to label frequency (full distribution in Appendix~\ref{app:labeldist}).

We report macro-F1 as the primary metric and identify a peak layer per encoder--corpus combination as the layer with the highest macro-F1. This peak-layer representation is used in the error-profile regression of Section~\ref{ss:rq3}. The peak layer here is selected based on mean macro-F1 across all five cross-validation folds. RQ3 is therefore conditional on this label-informed layer choice.

We evaluate against four baselines. Two compare encoder probes to surface-feature classifiers: a TF-IDF baseline uses unigram lexical features, and a stronger variant uses word unigrams and bigrams with up to 50,000 features; a metadata-only baseline uses essay length and proficiency level. These show how much L1 information can be recovered from surface text and coarse metadata alone.

The random-label baseline shuffles L1 labels while keeping representations fixed, checking whether above-chance performance requires a consistent mapping between labels and representations. The shuffled-representation baseline permutes the dimensions of each vector independently per essay \citep{belinkov2022probing}, checking whether above-chance performance requires the dimensional arrangement of the representations, not just their value distribution. Both controls are expected to perform near chance.

\subsection{Robustness Settings}
\label{ss:robustness_setup}

We evaluate robustness in two EFCAMDAT settings. The topic-heldout
setting tests whether L1 decodability persists when test prompts are
unseen during training. Here, ``topic'' refers to the EFCAMDAT writing-prompt ID. Prompt-specific lexical cues are words or phrases elicited by a particular prompt; for example, prompts such as ``Renovating your home'' and ``Writing a sick note'' are likely to elicit different topic vocabulary. We sample 20\% of prompt IDs within each proficiency band using seed 42 and take their union, yielding 25 held-out topics. We enforce
no learner overlap between train and test; the remaining 95 topics
form the training pool. The same linear probe and TF--IDF baseline
are trained on the training split and evaluated on the held-out
topics. Sensitivity to four additional prompt splits is reported in Appendix~\ref{app:promptsplit}.

The grammatical-correction setting tests how much L1 decodability
remains after overt grammatical errors are corrected. We use the
original--corrected matched subset from the Cleaned Error-coded
Subcorpus \citep{oksuz2025influence}. For each essay pair, we
extract encoder representations for both the original and the
corrected version. Using identical learner-grouped folds, we train
and evaluate separate probes on the original and corrected versions
under the same label inventory and evaluation setup.

\subsection{Reproducibility Details}
\label{ss:impl_details}

All experiments use frozen encoder representations with no fine-tuning. Hidden states are extracted from every transformer layer of each encoder. Encoder checkpoints are \texttt{bert-base-cased} (English BERT), \texttt{roberta-base} 
(RoBERTa), \texttt{bert-base-multilingual-cased} (mBERT), \texttt{xlm-roberta-base} (XLM-R), and \texttt{microsoft/mdeberta-v3-base} (mDeBERTa-v3), all loaded from the Hugging Face \texttt{transformers} library.

We implement the probe using \texttt{scikit-learn} \texttt{LogisticRegression} with L2 regularization ($C=1.0$), balanced class weights, and \texttt{random\_state=42}.

Hidden-state extraction was run on an NVIDIA RTX 3060 GPU (12\,GB VRAM); probing, regression, and analysis were run on CPU. The software environment used Python 3.10 with PyTorch 2.11, \texttt{transformers} 5.8, and \texttt{scikit-learn} 1.7. Full dataset and split statistics are reported in Appendix~\ref{app:repro}.

\section{Results}
\label{s:results}

The results are organized around three research questions: L1 decodability in two learner corpora (RQ1), robustness under held-out prompts and grammatical correction (RQ2), and the association between L1 separability and grammatical error profiles (RQ3).

\subsection{RQ1: L1 Decodability in Two Learner Corpora}
\label{ss:rq1}

\begin{figure*}[t]
  \centering
  \includegraphics[width=\textwidth]{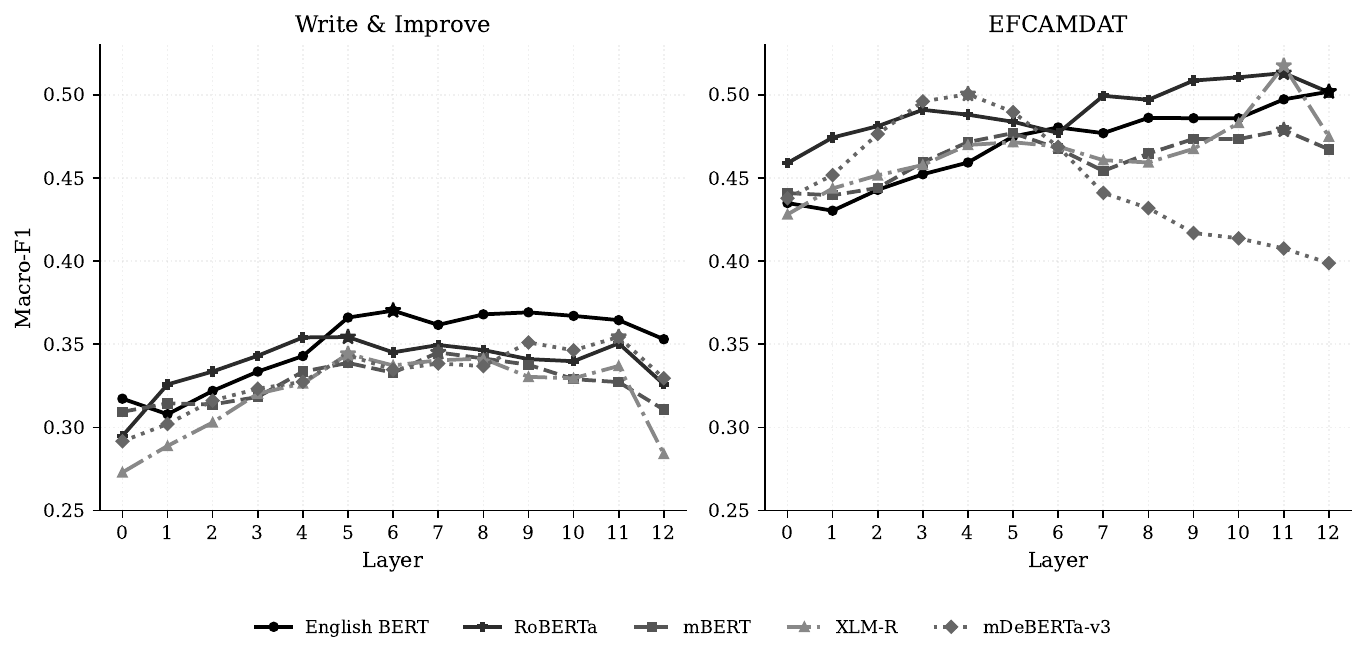}
  \caption{Layer-wise macro-F1 on W\&I (left) and EFCAMDAT (right). Stars mark peak layers.}
\label{fig:layerwise}
\end{figure*}

\begin{table}
  \centering
  \begin{tabular}{lcc}
    \hline
    \textbf{Model} & \textbf{W\&I} & \textbf{EFCAMDAT} \\
    \hline
    English BERT   & \textbf{0.370} & 0.502 \\
    RoBERTa        & 0.354 & 0.513 \\
    mBERT          & 0.345 & 0.479 \\
    XLM-R          & 0.344 & \textbf{0.517} \\
    mDeBERTa-v3    & 0.354 & 0.500 \\
    \hline
    TF-IDF unigram & 0.305 & 0.451 \\
    TF-IDF 1--2gram & 0.312 & 0.463 \\
    Metadata only  & 0.099 & 0.084 \\
    \hline
    Random label   & 0.088--0.108 & 0.113--0.116 \\
    Shuffled repr. & 0.099--0.106 & 0.108--0.112 \\
    \hline
  \end{tabular}
  \caption{Peak macro-F1 on W\&I and EFCAMDAT. TF-IDF baselines and 
  metadata-only rows report learner-grouped CV results. 
  Random-label and shuffled-representation baselines are 
  shown as ranges across encoders.}
  \label{tab:rq1}
\end{table}

We evaluate L1 decodability in two learner corpora through parallel within-corpus probing experiments. Table~\ref{tab:rq1} compares recoverability across two independently analyzed corpus settings, with learner-disjoint folds used within each corpus.
All five encoders recover L1-associated information above the random-label and shuffled-representation control baselines on both corpora. On EFCAMDAT, peak macro-F1 ranges from 0.479 to 0.517; on W\&I, it ranges from 0.344 to 0.370. The lower decodability on W\&I is consistent with that corpus being roughly seven times smaller and more imbalanced, with label counts ranging from 152 essays for German to 834 for Spanish.

Metadata alone (essay length and proficiency) does not predict L1 label above chance on either corpus (W\&I 0.099, EFCAMDAT 0.084), showing that these covariates alone do not account for L1 decodability. A TF-IDF unigram classifier reaches 0.305 on W\&I and 0.451 on EFCAMDAT, showing that lexical patterns carry some L1 information. Adding word bigrams raises TF-IDF macro-F1 to 0.312 on W\&I and 0.463 on EFCAMDAT. All five encoder probes remain above this stronger lexical baseline on both corpora.

Monolingual and multilingual encoders perform comparably. On W\&I, English BERT leads (0.370), with RoBERTa and mDeBERTa-v3 tied at 0.354. On EFCAMDAT, XLM-R leads marginally (0.517), followed by RoBERTa at 0.513 and English BERT at 0.502. No consistent multilingual advantage appears across these five encoders.

We also test cross-corpus transfer by training on one corpus and evaluating on the other, using the source-corpus RQ1 peak layer. Table~\ref{tab:transfer} reports the results. Encoder performance remains above chance in both directions, but is lower than within-corpus probing.

\begin{table}[t]
  \centering
  \small
  \setlength{\tabcolsep}{4pt}
  \begin{tabular}{lccc}
    \hline
    \textbf{Train $\rightarrow$ Test} & \textbf{Encoder F1} & \textbf{TF-IDF} & \textbf{Chance} \\
    \hline
    EFCAMDAT $\rightarrow$ W\&I & 0.347--0.398 & 0.363 & 0.111 \\
    W\&I $\rightarrow$ EFCAMDAT & 0.238--0.259 & 0.213 & 0.111 \\
    \hline
  \end{tabular}
  \caption{Cross-corpus transfer macro-F1. Encoder values are ranges across the five encoders; TF-IDF uses word unigrams and bigrams.}
  \label{tab:transfer}
\end{table}

Figure~\ref{fig:layerwise} shows that decodability is not confined to a single layer. For English BERT, RoBERTa, mBERT, and XLM-R, peaks fall in upper layers on EFCAMDAT (layers 11--12) and in lower-mid layers on W\&I (layers 5--7). mDeBERTa-v3 shows the opposite pattern, peaking at layer 4 on EFCAMDAT and layer 11 on W\&I. 
Because the best-performing layer varies across both encoders and corpora, we report results from the peak layer for each encoder--corpus pair rather than fixing a single layer for all models.

Per-label F1 varies substantially across L1 groups (Table~\ref{tab:perlabel}). Arabic and Japanese rank at or near the top in both corpora across encoders, even though they contribute far fewer essays in W\&I (396 and 326, respectively) than in EFCAMDAT (2,400 each). French ranks near the bottom in both corpora. Arabic and Japanese rank near the top and French near the bottom in both corpora, alongside substantial corpus-specific differences such as Chinese.

In EFCAMDAT, where all nine labels contribute 2,400 essays each, Portuguese has the lowest per-label F1 (0.423--0.454), so sample size alone does not determine decodability. Chinese shows the largest between-corpus gap: F1 ranges from 0.222 to 0.301 on W\&I but from 0.505 to 0.562 on EFCAMDAT. Although Chinese is one of the smaller W\&I groups, German and Turkish are smaller, so sample size alone cannot explain this gap. We therefore treat Chinese-specific estimates, including the negative RQ3 slopes, as corpus-sensitive descriptive patterns rather than primary evidence.

\begin{table}[t]
  \centering
  \footnotesize
  \setlength{\tabcolsep}{2pt}
  \begin{tabular}{lccccc}
    \hline
    \textbf{Label} & \textbf{E-BERT} & \textbf{RoBERTa} &
    \textbf{mBERT} & \textbf{XLM-R} & \textbf{mDeB} \\
    \hline
    \multicolumn{6}{l}{\textit{W\&I}} \\
    Arabic     & \textbf{0.511} & 0.479 & 0.494 & 0.492 & 0.491 \\
    Chinese    & 0.259 & 0.222 & 0.249 & 0.250 & \textbf{0.301} \\
    French     & 0.223 & \textbf{0.262} & 0.191 & 0.248 & 0.241 \\
    German     & 0.397 & 0.395 & 0.320 & 0.380 & \textbf{0.419} \\
    Italian    & 0.327 & \textbf{0.351} & 0.298 & 0.312 & 0.302 \\
    Japanese   & \textbf{0.532} & 0.508 & 0.517 & 0.464 & 0.508 \\
    Portuguese & \textbf{0.372} & 0.368 & \textbf{0.372} & 0.347 & 0.340 \\
    Spanish    & 0.473 & 0.476 & \textbf{0.484} & 0.470 & 0.437 \\
    Turkish    & \textbf{0.389} & 0.341 & 0.326 & 0.297 & 0.311 \\
    \hline
    \multicolumn{6}{l}{\textit{EFCAMDAT}} \\
    Arabic     & 0.515 & 0.554 & 0.472 & \textbf{0.567} & 0.544 \\
    Chinese    & 0.517 & 0.556 & 0.505 & \textbf{0.562} & 0.553 \\
    French     & 0.434 & 0.464 & 0.417 & \textbf{0.473} & 0.458 \\
    German     & 0.502 & 0.502 & 0.479 & \textbf{0.509} & 0.501 \\
    Italian    & \textbf{0.490} & 0.474 & 0.463 & 0.472 & 0.454 \\
    Japanese   & 0.570 & \textbf{0.583} & 0.546 & 0.570 & 0.532 \\
    Portuguese & \textbf{0.454} & 0.445 & 0.423 & 0.444 & 0.447 \\
    Spanish    & 0.520 & 0.519 & 0.503 & \textbf{0.537} & 0.503 \\
    Turkish    & 0.518 & 0.524 & 0.503 & \textbf{0.526} & 0.512 \\
    \hline
  \end{tabular}
  \caption{Per-label F1 on W\&I (upper) and EFCAMDAT (lower) under mean pooling at peak layer. Bold indicates best encoder per label.}
  \label{tab:perlabel}
\end{table}

\subsection{RQ2: Robustness under Held-Out Prompts and Correction}
\label{ss:rq2}

We test robustness in two EFCAMDAT settings: held-out prompts and grammatical correction. The held-out-prompt setting asks whether L1-associated information remains recoverable when test prompts are unseen during training; the correction setting asks how much remains after overt grammatical errors are corrected.

Held-out-prompt macro-F1 ranges from 0.409 to 0.448 across encoders, remaining well above the shuffled-representation baseline (Table~\ref{tab:rq2}). TF--IDF drops more sharply under the same setting, suggesting that encoder representations retain recoverable L1-associated information more robustly than surface lexical patterns when test prompts are unseen.

\begin{table}[t]
  \centering
  \small
  \begin{tabular}{lccc}
    \hline
    \multicolumn{4}{l}{\textit{Topic-heldout evaluation (EFCAMDAT, 25 held-out topics)}} \\
    \hline
    \textbf{Model} & \textbf{Standard F1} & \textbf{Held-out F1} & $\boldsymbol{\Delta}$ \\
    \hline
    XLM-R        & 0.517 & 0.448 & $-$0.069 \\
    RoBERTa      & 0.513 & 0.440 & $-$0.073 \\
    English BERT & 0.502 & 0.434 & $-$0.068 \\
    mDeBERTa-v3  & 0.500 & 0.434 & $-$0.066 \\
    mBERT        & 0.479 & 0.409 & $-$0.070 \\
    TF-IDF       & 0.451 & 0.360 & $-$0.091 \\
    \hline
    \multicolumn{4}{l}{\textit{Correction robustness (EFCAMDAT, $N = 13{,}746$)}} \\
    \hline
    \textbf{Model} & \textbf{Original F1} & \textbf{Corrected F1} & $\boldsymbol{\Delta}$ \\
    \hline
    English BERT & 0.504 & 0.473 & $-$0.030 \\
    XLM-R        & 0.510 & 0.464 & $-$0.046 \\
    RoBERTa      & 0.508 & 0.463 & $-$0.045 \\
    mBERT        & 0.467 & 0.444 & $-$0.023 \\
    mDeBERTa-v3  & 0.490 & 0.439 & $-$0.052 \\
    \hline
  \end{tabular}
  \caption{Robustness results on EFCAMDAT. The upper panel compares standard and topic-heldout evaluation. The lower panel compares original and grammatically corrected essays in a matched subset.}
  \label{tab:rq2}
\end{table}

On the correction-matched subset ($N = 13{,}746$), corrected-text macro-F1 ranges from 0.439 to 0.473, remaining well above the shuffled-representation baseline. The drop from original to corrected text ranges from 0.023 to 0.052. After whitespace normalization, 99.2\% of the original--corrected pairs differ. The median token-level edit distance is 11.4\% of the original essay length, with a corpus-level rate of 15.1\%. The resulting drop in F1 therefore cannot be attributed to grammatical-error removal alone. Appendix~\ref{app:cosine} shows that original and corrected representations remain highly similar across encoders.

In both robustness settings, L1 prediction remains above the control baseline. We next ask whether particular grammatical error profiles are associated with stronger L1 separability.

\subsection{RQ3: Error-Profile Association}
\label{ss:rq3}

Having established that L1-associated information is recoverable under corpus, prompt, and correction controls, we next ask whether its strength varies with the grammatical error profile of the essay: do essays with higher rates of a particular error category receive stronger probe separability for their L1 group?

To measure probe separability at the essay level, we define the probe margin $m_i$ as the difference between the logit the probe assigns to the correct L1 and the highest logit it assigns to any other L1:
\begin{equation}
m_i = s_i(y_i) - \max_{l \neq y_i} s_i(l)
\label{eq:margin}
\end{equation}
where $s_i(l)$ is the probe's logit for label $l$ and $y_i$ is the essay's true L1.
The margin is computed out of fold: for each essay, we use the prediction from the probe whose learner-grouped test fold contains that essay's learner. A positive $m_i$ means the probe ranked the correct L1 first; a larger value reflects stronger separability.

For each error category $c$, we regress $m_i$ on the error rate (errors per 100 words, z-scored across essays), controlling for proficiency level and log essay length.
The key parameter is the L1-specific slope $\beta_{y_i,c}$: within a given L1 group, does a higher rate of category-$c$ errors predict a higher probe margin?
Formally:
\begin{equation}
m_i = \alpha_{y_i} + \beta_{y_i,c}\,z_{i,c} + \boldsymbol{\gamma}^\top \mathbf{p}_i + \delta \log w_i + \varepsilon_i
\label{eq:regression}
\end{equation}
The intercept $\alpha_{y_i}$ captures the baseline margin for each L1 group. A positive $\beta_{y_i,c}$ means that essays with more category-$c$ errors receive higher probe margins for that L1, so the probe separates them more strongly toward their true group.
$\boldsymbol{\gamma}^\top \mathbf{p}_i$ 
is a vector of proficiency level fixed effects, $w_i$ is essay word count, and $\varepsilon_i$ is the error term.

Standard errors are clustered by learner \citep{colin2015practitioner} and Holm--Bonferroni correction is applied across label-specific slope tests within each encoder \citep{holm1979simple}.
Results are reported for English BERT, RoBERTa, and XLM-R, using the RQ1 peak layer for each encoder.

\begin{figure}[t]
  \centering
  \includegraphics[width=\columnwidth]{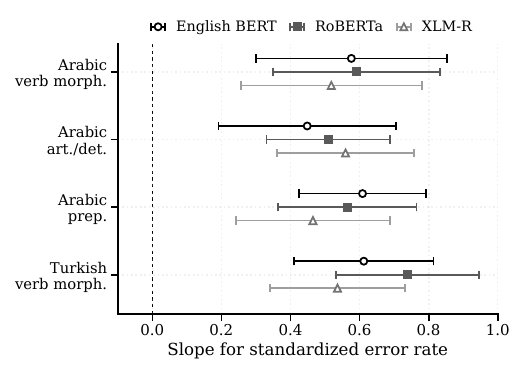}
  \caption{Label-specific associations between grammatical error rates and probe margin in W\&I.
Points show slopes for standardized error rates with 95\% confidence intervals.
Patterns shown are Holm-significant and consistent in sign across all three encoders; full results are in Appendix~\ref{app:rq3full}.}
  \label{fig:rq3}
\end{figure}

The regression yields four label-specific patterns that survive Holm correction consistently across all three encoders (Figure~\ref{fig:rq3}). Arabic essays show positive associations with verb morphology, article/determiner, and preposition error rates; Turkish essays show a positive association with verb morphology errors.
These patterns align with specific English--L1 contrasts discussed in prior work.
Arabic differs from English in article use, including the absence of an indefinite article, as well as in prepositional mappings and the expression of tense and aspect \citep{oksuz2025influence,altakhaineh2019prepositions,btoosh2019tense}.
Turkish verbal morphology encodes tense, agreement, and aspect through suffixal concatenation, contrasting with English verbal morphology \citep{jarvis2008crosslinguistic,odlin1989language}.
Word-order errors yielded no Holm-significant label-specific associations in W\&I.
The four positive patterns are tied to specific L1 groups rather than reflecting global error rates; adding prompt fixed effects does not remove them (Appendix~\ref{app:rq3prompt}).

Several negative slopes are also significant, indicating that higher error rates in those categories are associated with lower true-L1 margins rather than stronger separability; full results are in Appendix~\ref{app:rq3full}.
Appendix~\ref{app:qualitative} gives illustrative high-margin examples for the main positive associations, and Appendix~\ref{app:rq3extended} reports an exploratory extension to additional W\&I error categories.

We then test these four associations with category-specific corrections. For each focal ERRANT category, we apply only the corresponding gold edits to held-out essays and score the original and corrected versions with the same fold-specific probe. Table~\ref{tab:intervention} reports the change in true-L1 margin. Correcting Arabic article/determiner and verb-morphology errors reduces the margin for all three encoders; all six effects remain significant after Holm correction.

\begin{table}[t]
  \centering
  \small
  \setlength{\tabcolsep}{3pt}
  \begin{tabular}{lrrr}
    \hline
    \textbf{Pattern} & \textbf{E-BERT} & \textbf{RoBERTa} & \textbf{XLM-R} \\
    \hline
    Arabic $\times$ article/det & $-0.153^{*}$ & $-0.104^{*}$ & $-0.141^{*}$ \\
    Arabic $\times$ preposition & $-0.030$ & $+0.003$ & $-0.025$ \\
    Arabic $\times$ verb morph & $-0.163^{*}$ & $-0.094^{*}$ & $-0.084^{*}$ \\
    Turkish $\times$ verb morph & $-0.051$ & $-0.144^{*}$ & $-0.028$ \\
    \hline
  \end{tabular}
  \caption{Change in true-L1 margin after targeted ERRANT-category correction. Asterisks indicate Holm-adjusted $p<.05$ across the 12 model-by-pattern tests.}
  \label{tab:intervention}
\end{table}

\section{Discussion}
\label{s:discussion}

NLI studies have established that learner writing contains information predictive of a writer's L1. We find that this information is also linearly recoverable from frozen encoder representations in two learner corpora. Probes trained on one corpus perform above chance when tested on the other, although transfer is uneven. Probes trained on EFCAMDAT reach performance on W\&I comparable to within-corpus probing, whereas transfer in the reverse direction is substantially weaker.

English-only and multilingual encoders perform comparably on both corpora. Prior work has shown that multilingual models retain language identity when inputs come from typologically diverse languages \citep{libovicky2020language,zheng2022probing}. In our setting, all inputs are English learner essays. The results suggest that multilingual pretraining offers no consistent advantage for recovering L1-associated variation in such texts.

Holding out writing prompts and using corrected essays both lower prediction performance, but L1 information remains recoverable above the shuffled-representation baseline. These results show that L1 decodability persists beyond the original prompts and uncorrected essays.

In W\&I, essays with higher rates of certain grammatical errors tend to have larger true-L1 probe margins. Four L1--error associations appear consistently across three encoders, but only two show significant margin decreases after targeted correction in all three. The two analyses therefore offer different evidence: error rates identify patterns associated with stronger L1 separability, while targeted edits test whether changing those errors affects the probe margins. Together, they link part of the recoverable variation to grammatical patterns in learner writing.

\section{Conclusion}
\label{s:conclusion}

We examined whether L1-associated variation in learner English is linearly recoverable from frozen encoder representations, and how much of it persists under held-out-prompt evaluation and grammatical correction. Across five encoders and two corpora, L1-associated information is recoverable above control baselines and consistently exceeds a word unigram--bigram TF--IDF baseline, while monolingual encoders perform comparably to multilingual ones. Held-out-prompt evaluation and using corrected essays both reduce performance, but neither removes the signal. In Write \& Improve, stronger L1 separability is linked to specific grammatical error profiles consistent with English--L1 structural contrasts. Targeted correction supports the Arabic article/determiner and verb-morphology associations across all three analyzed encoders.

Taken together, these results show that pretrained encoder representations retain systematic L1-associated variation in learner English, part of which aligns with interpretable patterns in learner production. Future work can extend the analysis to discourse-level features such as connective use and clause structure.

\section*{Limitations}

Four aspects of the present study bound the scope of its findings. 
First, the error-profile analysis in RQ3 is observational; the regression design does not distinguish between alternative causal explanations of the co-variation between representation-level separability and learner error profiles. The targeted correction analysis tests four focal associations at the input level, and RQ3 uses layers selected by L1 prediction performance in RQ1. Estimates for smaller W\&I groups, including German, Turkish, and Chinese, should be interpreted cautiously; Chinese is additionally corpus-sensitive in our results, showing the largest between-corpus gap in per-label F1.

Second, the ERRANT-based analysis captures only overt correction categories. L1-associated variation may also involve subtler patterns of lexical choice, collocation, discourse organization, and constructional preferences that are not captured by these annotations.

Third, EFCAMDAT labels are corpus-defined proxies based on the dominant language of each nationality group, not self-reported individual L1; these results should be read as population-level corpus evidence. 
Fourth, more recent encoder-only architectures such as ModernBERT \citep{warner2025smarter} were not included; whether the patterns we report extend to these models is a natural direction for future work.

\section*{Data and Code Availability}
Write \& Improve 2024 and EFCAMDAT are established learner corpora available through their respective research-access procedures. Because the corpora are distributed under separate access conditions, we do not redistribute the raw essays. We provide preprocessing scripts, learner/topic split files, probing scripts, and environment requirements needed to reproduce the reported experiments once corpus access is obtained. The code is available at \url{https://github.com/hjeonn/l1-probe}.

\section*{Ethical Considerations}
This study uses two established learner corpora distributed for research use, Write \& Improve 2024 and EFCAMDAT, both of which are 
anonymized and released for research purposes. No new data collection was conducted. The findings concern population-level patterns in learner writing and are not intended to profile or identify individual learners.
Although the present analysis is conducted at the population level for research purposes, techniques for inferring demographic properties from text carry risks of misuse in assessment or surveillance contexts, and should not be applied to individual learners without appropriate safeguards. Models or probes of this kind should not be used for placement, assessment, surveillance, or automated decision-making about individual learners.


\section*{Acknowledgments}
AI assistants were used to assist with manuscript revision and code debugging. The author reviewed and verified the resulting changes.

\bibliography{myref}

\clearpage

\appendix

\section{Dataset and Split Statistics}
\label{app:repro}

\subsection{Write \& Improve 2024}
\label{app:labeldist}

The aligned-9 subset of Write \& Improve 2024 contains 3,077 essays from 410 learners across 50 prompts. Labels are self-reported by learners at submission time. Table~\ref{tab:wi_dist} reports the essay and learner counts per L1 label. The distribution is uneven, ranging from 152 essays for German to 834 for Spanish; class weights are set inversely proportional to label frequency in all probing experiments.

\begin{table}[h]
  \centering
  \small
  \begin{tabular}{lrr}
    \hline
    \textbf{Label} & \textbf{Essays} & \textbf{Learners} \\
    \hline
    Spanish    & 834 & 59 \\
    Portuguese & 596 & 55 \\
    Arabic     & 396 & 44 \\
    Japanese   & 326 & 48 \\
    Italian    & 253 & 33 \\
    French     & 192 & 38 \\
    Chinese    & 174 & 44 \\
    Turkish    & 154 & 40 \\
    German     & 152 & 49 \\
    \hline
    Total      & 3,077 & 410 \\
    \hline
  \end{tabular}
  \caption{W\&I aligned-9 label distribution.}
  \label{tab:wi_dist}
\end{table}

\subsection{EFCAMDAT}

The EFCAMDAT aligned-9 sample contains 21,600 essays from 14,479 learners across 120 topics. Labels are nationality-based corpus-defined L1 proxies. The Chinese label uses the \texttt{cn} nationality group only; \texttt{tw} is excluded. Table~\ref{tab:efcam_bands} shows the level-stratified sampling design: 600 essays are sampled per label per proficiency band, yielding 2,400 essays per label.

\begin{table}[h]
  \centering
  \small
  \begin{tabular}{lr}
    \hline
    \textbf{Level band} & \textbf{Essays} \\
    \hline
    L1--3  (A1) & 5,400 \\
    L4--6  (A2) & 5,400 \\
    L7--9  (B1) & 5,400 \\
    L10--15 (B2/C1) & 5,400 \\
    \hline
    Total & 21,600 \\
    \hline
  \end{tabular}
  \caption{EFCAMDAT level-stratified sampling.}
  \label{tab:efcam_bands}
\end{table}

\subsection{Topic-Heldout Split}
\label{app:topicheldout}

Table~\ref{tab:topic_heldout} summarizes the topic-heldout evaluation split used in Section~\ref{ss:rq2}. Twenty-five EFCAMDAT topics are held out for testing. Training examples are drawn from the remaining 95 topics after removing learners who appear in the held-out test set, ensuring no learner overlap between train and test.

\begin{table}[h]
  \centering
  \small
  \begin{tabular}{lr}
    \hline
    \textbf{Property} & \textbf{Value} \\
    \hline
    Total topics        & 120 \\
    Held-out topics     & 25  \\
    Train essays        & 12,622 \\
    Test essays         & 4,970  \\
    Learner overlap     & 0 \\
    Test label range    & 534--566 \\
    Train label range   & 1,025--1,755 \\
    Empty label $\times$ level-band cells & 0 \\
    Essays used in split & 17,592 \\
    \hline
  \end{tabular}
  \caption{Topic-heldout split statistics for EFCAMDAT.}
  \label{tab:topic_heldout}
\end{table}

\subsection{Correction-Matched Subset}
\label{app:correction}

The correction robustness analysis uses a matched subset of EFCAMDAT essays for which both original and grammatically corrected versions are available. Table~\ref{tab:correction} summarizes the subset. Label counts range from 1,250 for Chinese to 1,786 for Arabic; this imbalance reflects uneven annotation coverage across labels (54.9--78.8\%).

\begin{table}[h]
  \centering
  \small
  \begin{tabular}{lr}
    \hline
    \textbf{Property} & \textbf{Value} \\
    \hline
    Essays              & 13,746 \\
    Labels              & 9 \\
    Min label count     & 1,250 (Chinese) \\
    Max label count     & 1,786 (Arabic) \\
    Split               & learner-level group \\
    \hline
  \end{tabular}
  \caption{Correction-matched subset statistics for EFCAMDAT.}
  \label{tab:correction}
\end{table}

\section{Additional Results}
\label{app:results}

\subsection{CLS Pooling Sensitivity}
\label{app:cls}

Table~\ref{tab:cls} reports macro-F1 under CLS and mean pooling for all five encoders on both corpora. Mean pooling outperforms CLS pooling in all ten encoder--corpus combinations. The gap is largest for mDeBERTa-v3, with gains of 0.176 on EFCAMDAT and 0.121 on W\&I. 

\begin{table}[h]
  \centering
  \small
  \setlength{\tabcolsep}{3pt}
  \begin{tabular}{llrrr}
    \hline
    \textbf{Corpus} & \textbf{Model} &
    \textbf{CLS} & \textbf{Mean} & $\boldsymbol{\Delta}$ \\
    \hline
    \multirow{5}{*}{EFCAMDAT}
      & English BERT  & 0.451 & 0.502 & $+$0.051 \\
      & RoBERTa       & 0.493 & 0.513 & $+$0.020 \\
      & mBERT         & 0.425 & 0.479 & $+$0.054 \\
      & XLM-R         & 0.470 & 0.517 & $+$0.047 \\
      & mDeBERTa-v3   & 0.325 & 0.500 & $+$0.176 \\
    \hline
    \multirow{5}{*}{W\&I}
      & English BERT  & 0.311 & 0.370 & $+$0.059 \\
      & RoBERTa       & 0.301 & 0.354 & $+$0.053 \\
      & mBERT         & 0.281 & 0.345 & $+$0.064 \\
      & XLM-R         & 0.271 & 0.344 & $+$0.073 \\
      & mDeBERTa-v3   & 0.233 & 0.354 & $+$0.121 \\
    \hline
  \end{tabular}
  \caption{CLS vs.\ mean pooling macro-F1. $\Delta$ = mean $-$ CLS.}
  \label{tab:cls}
\end{table}
\subsection{Input Truncation Sensitivity}
\label{app:truncation}

Untruncated token lengths were measured separately for each encoder tokenizer. Across tokenizers, 16.2--26.5\% of W\&I essays and 1.3--4.8\% of EFCAMDAT essays exceed 256 tokens. In W\&I, fewer than 3\% of essays through A2+ exceed the limit, compared with approximately 55--84\% at C1 and 91--100\% at C2. At the original 256-token peak layers, increasing the limit to 512 tokens changes W\&I macro-F1 by +0.0003 to +0.0081 across encoders.

\subsection{Held-Out Prompt Split Sensitivity}
\label{app:promptsplit}

We repeat the held-out-prompt procedure with four additional random seeds (43--46), using the same proficiency-band sampling and learner-exclusion procedure and fixing each encoder to its RQ1 EFCAMDAT peak layer. Mean macro-F1 across the five splits ranges from 0.434 to 0.471 across encoders, with split-level values ranging from 0.395 to 0.495.

\subsection{Representation Similarity after Correction}
\label{app:cosine}

We compare mean-pooled representations of original and corrected essays using cosine similarity. Table~\ref{tab:cosine} reports mean cosine similarity at layer 0, at the peak probing layer, and at the final layer for each encoder. At layer 0 and the peak layer, original and corrected representations remain highly similar across all encoders (0.963--0.997). The drop in probe performance reported in Section~\ref{ss:rq2} therefore occurs despite high overall representation similarity.
High overall similarity, however, does not identify which representation dimensions carry the L1-associated signal.

\begin{table}[h]
  \centering
  \small
  \setlength{\tabcolsep}{4pt}
  \begin{tabular}{lrrrr}
    \hline
    \textbf{Model} &
    \textbf{L0 cos.} & \textbf{Peak L} &
    \textbf{Peak cos.} & \textbf{Final cos.} \\
    \hline
    English BERT  & 0.963 & 12 & 0.978 & 0.978 \\
    RoBERTa       & 0.985 & 11 & 0.996 & 0.996 \\
    mBERT         & 0.966 & 11 & 0.985 & 0.956 \\
    XLM-R         & 0.970 & 11 & 1.000 & 1.000 \\
    mDeBERTa-v3   & 0.974 &  4 & 0.991 & 0.980 \\
    \hline
  \end{tabular}
  \caption{Mean cosine similarity between original and corrected essay representations on the EFCAMDAT correction-matched subset. Peak L denotes the peak probing layer for each encoder.}
  \label{tab:cosine}
\end{table}

\subsection{Qualitative Examples of High-Margin L1 Patterns}
\label{app:qualitative}

These illustrative high-margin examples are selected from learner essays that receive high true-L1 margins across encoders and show high rates of the error category associated with their L1 in Section~\ref{ss:rq3}. They are intended to make the aggregate regression patterns concrete, rather than to identify the causal features used by the probes. Original learner text is preserved verbatim, except for bracketed insertions used to mark omitted words in selected examples. Essays contain other error types, and we highlight only short excerpts relevant to the focal category. Because three of the four strongest positive associations involve Arabic, the examples include multiple Arabic essays, each illustrating a different error category.

\paragraph{Arabic---article/determiner.}
The essay shows repeated article/determiner omissions, as in ``being a famous presenter in [a] big channel'' and ``writing [a] book about media''.

\paragraph{Arabic---prepositions.}
The essay contains a preposition-choice error in a short text, as in ``it is very kind from you''. This example illustrates the preposition category in a high-margin Arabic essay.

\paragraph{Arabic---verb morphology.}
The essay shows repeated verb-form and tense deviations, including ``Now television is using for more than only tool of entertainmennts'', ``Schools now using television as part of tools'', and ``Television is bring what happenning around the world''.

\paragraph{Turkish---verb morphology.}
The essay shows verb-agreement and non-finite verb-form deviations, including ``I generally watches films and tv series'', ``computer games wasting my time'', and ``I prefer spend my times for this things''.

\subsection{RQ3 Full Label-Specific Results}
\label{app:rq3full}

Table~\ref{tab:rq3full} reports all label-specific slopes surviving Holm--Bonferroni correction ($p < 0.05$) in the W\&I error-profile regression, across all three encoders and all four error categories. Positive values indicate that higher error rates are associated with stronger true-L1 margins for that label; negative values indicate the opposite. Patterns reported in the main text (Figure~\ref{fig:rq3}) are those consistent in sign across all three encoders.

\begin{table}[h]
  \centering
  \small
  \setlength{\tabcolsep}{4pt}
  \begin{tabular}{lllrr}
    \hline
    \textbf{Model} & \textbf{Category} &
    \textbf{Label} & $\hat{\boldsymbol{\beta}}$ &
    \textbf{Holm } $p$ \\
    \hline
    E-BERT   & article/det  & Arabic   & $+$0.448 & 0.020   \\
    E-BERT   & preposition  & Arabic   & $+$0.608 & $<$0.001 \\
    E-BERT   & preposition  & Chinese  & $-$0.620 & 0.001   \\
    E-BERT   & verb morph   & Arabic   & $+$0.576 & 0.001   \\
    E-BERT   & verb morph   & Turkish  & $+$0.612 & $<$0.001 \\
    \hline
    RoBERTa  & article/det  & Arabic   & $+$0.509 & $<$0.001 \\
    RoBERTa  & article/det  & Chinese  & $-$0.369 & 0.038   \\
    RoBERTa  & preposition  & Arabic   & $+$0.564 & $<$0.001 \\
    RoBERTa  & verb morph   & Arabic   & $+$0.592 & $<$0.001 \\
    RoBERTa  & verb morph   & Turkish  & $+$0.739 & $<$0.001 \\
    \hline
    XLM-R    & article/det  & Arabic   & $+$0.559 & $<$0.001 \\
    XLM-R    & article/det  & French   & $-$0.347 & 0.046   \\
    XLM-R    & preposition  & Arabic   & $+$0.465 & 0.002   \\
    XLM-R    & verb morph   & Arabic   & $+$0.518 & 0.004   \\
    XLM-R    & verb morph   & Turkish  & $+$0.536 & $<$0.001 \\
    \hline
  \end{tabular}
  \caption{Holm--Bonferroni corrected label-specific slopes ($p < 0.05$) from the W\&I error-profile regression. All four error categories are included; word-order errors yielded no surviving slopes in any encoder.}
  \label{tab:rq3full}
\end{table}

\subsection{Prompt Fixed-Effects Sensitivity for RQ3}
\label{app:rq3prompt}

Table~\ref{tab:rq3prompt} compares the base W\&I error-profile regression with a sensitivity model that adds prompt fixed effects. The four focal label--category associations remain positive and significant after Holm correction in both models.

\begin{table}[h]
  \centering
  \scriptsize
  \setlength{\tabcolsep}{2pt}
  \resizebox{\columnwidth}{!}{%
  \begin{tabular}{lllrrr}
    \hline
    \textbf{Model} & \textbf{Category} & \textbf{Label} &
    \textbf{Base $\hat{\beta}$} & 
    \textbf{FE $\hat{\beta}$} & 
    \textbf{FE Holm $p$} \\
    \hline
    E-BERT  & article/det & Arabic  & $+$0.448 & $+$0.451 & 0.017 \\
    E-BERT  & preposition & Arabic  & $+$0.608 & $+$0.592 & $<$0.001 \\
    E-BERT  & verb morph  & Arabic  & $+$0.576 & $+$0.567 & 0.001 \\
    E-BERT  & verb morph  & Turkish & $+$0.612 & $+$0.581 & $<$0.001 \\
    \hline
    RoBERTa & article/det & Arabic  & $+$0.509 & $+$0.514 & $<$0.001 \\
    RoBERTa & preposition & Arabic  & $+$0.564 & $+$0.559 & $<$0.001 \\
    RoBERTa & verb morph  & Arabic  & $+$0.592 & $+$0.596 & $<$0.001 \\
    RoBERTa & verb morph  & Turkish & $+$0.739 & $+$0.725 & $<$0.001 \\
    \hline
    XLM-R   & article/det & Arabic  & $+$0.559 & $+$0.571 & $<$0.001 \\
    XLM-R   & preposition & Arabic  & $+$0.465 & $+$0.459 & 0.003 \\
    XLM-R   & verb morph  & Arabic  & $+$0.518 & $+$0.530 & 0.002 \\
    XLM-R   & verb morph  & Turkish & $+$0.536 & $+$0.510 & $<$0.001 \\
    \hline
  \end{tabular}%
  }
  \caption{Prompt fixed-effects sensitivity for the four focal W\&I RQ3 patterns. FE denotes the model with prompt fixed effects.}
  \label{tab:rq3prompt}
\end{table}

\subsection{Exploratory Extension to Additional ERRANT Categories}
\label{app:rq3extended}

As an exploratory W\&I-only extension, we inspected three additional ERRANT-derived categories: noun number, word form, and pronoun use. This analysis extends the primary four-category analysis to additional W\&I categories, so we apply Holm correction within this exploratory family for each encoder.

Table~\ref{tab:rq3extended} reports sign-consistent patterns from this analysis. Pronoun errors show the clearest additional associations, with positive slopes for Arabic and Turkish and negative slopes for German and French across all three encoders. These patterns are descriptive: unlike the primary Arabic and Turkish verb/article/preposition patterns, they do not admit a simple typological interpretation. Noun-number errors do not yield a robust pattern, and word-form errors show only a weaker Arabic pattern. Overall, the extension supports the selectivity of the main RQ3 findings.

\begin{table}[t]
\centering
\small
\setlength{\tabcolsep}{4pt}
\begin{tabular}{llrrr}
\hline
\textbf{Category} & \textbf{Label} & \textbf{BERT} & \textbf{RoBERTa} & \textbf{XLM-R} \\
\hline
Pronoun & German  & $-0.833^{*}$ & $-0.584^{*}$ & $-0.582^{*}$ \\
Pronoun & Arabic  & $0.430^{*}$  & $0.469^{*}$  & $0.449^{*}$ \\
Pronoun & Turkish & $0.430^{*}$  & $0.474^{*}$  & $0.332$ \\
Pronoun & French  & $-0.250$     & $-0.360^{*}$ & $-0.290^{*}$ \\
Word form & Arabic & $0.377^{*}$ & $0.224$      & $0.301$ \\
\hline
\end{tabular}
\caption{Exploratory W\&I-only label-specific slopes for additional ERRANT categories. Values are standardized slopes for true-L1 margins. Asterisks indicate Holm-significant slopes within the exploratory category family for each encoder.}
\label{tab:rq3extended}
\end{table}

\end{document}